\documentclass[10pt,twocolumn,letterpaper]{article}

 \usepackage[pagenumbers]{cvpr} 

\definecolor{cvprblue}{rgb}{0.21,0.49,0.74}
\usepackage[pagebackref,breaklinks,colorlinks,allcolors=cvprblue]{hyperref}
\usepackage{fontawesome5}
\usepackage{multirow}
\usepackage{adjustbox}
 
\usepackage{booktabs}
\usepackage{amsmath}
\usepackage{amssymb}

\usepackage{amsthm}

\usepackage{xcolor}
\usepackage{colortbl}
\usepackage{graphicx}
\usepackage{pifont}
\definecolor{vanillagray}{RGB}{237,237,237}
\definecolor{blue}{RGB}{245,240,250}

\def\confName{CVPR}
\def\confYear{2027}

\title{RoCA: Recover-or-Calibrate Ambiguity-Aware Decoding for Hallucination Mitigation in Large Vision-Language Models}

\author{
	Jingyu Zhong\textsuperscript{1} \quad
	Ronghua Shang\textsuperscript{1}\thanks{Corresponding author.} \quad
	Weitong Zhang\textsuperscript{1} \quad
	Shasha Mao\textsuperscript{1} \quad
	Jie Feng\textsuperscript{1} \\
	\textsuperscript{1}Xidian University
}

\begin{document}
\maketitle
\begin{abstract}
Large vision-language models (LVLMs) often hallucinate visually unsupported objects when image evidence is ambiguous. Existing training-free decoding methods enhance visual evidence or suppress contextual priors, but give limited consideration to whether additional observation can resolve the ambiguity. Our controlled analyses show that objects with comparable initial ambiguity can exhibit markedly different recovery gains under local re-observation. This finding suggests that decoding interventions should account for both current ambiguity and the benefit of further observation. Motivated by these findings, we propose Recover-or-Calibrate Ambiguity-Aware Decoding (RoCA), a training-free framework that explicitly models recoverability to jointly control visual evidence recovery and contrastive calibration. RoCA first contrasts global and candidate local predictions against a shared region-masked counterfactual reference to assess the relative visual support. Building on this formulation, RoCA estimates recoverability from entropy reduction across candidate local views and checks the selected view for stability under a mild perturbation. Further, we derive the intervention strength via both the estimated recoverability and the current ambiguity: local visual features are injected at decoder layers where global and local predictions increasingly diverge, while contrastive correction is scaled by the estimated ambiguity left unresolved. Across three LVLMs, RoCA improves POPE accuracy averaged across three splits by 1.97–5.51 percentage points over vanilla decoding, reduces CHAIR$_\textit{S}$ scores by 3.6–10.4 points, and achieves the highest overall MME scores among the compared methods. The code will be made publicly available upon acceptance.

\end{abstract}

\vspace{-3mm}
\section{Introduction}
\vspace{-1mm}
\begin{figure}[hbt]
	\centering
	\includegraphics[width=1\linewidth,trim=20 268 146 21,clip]{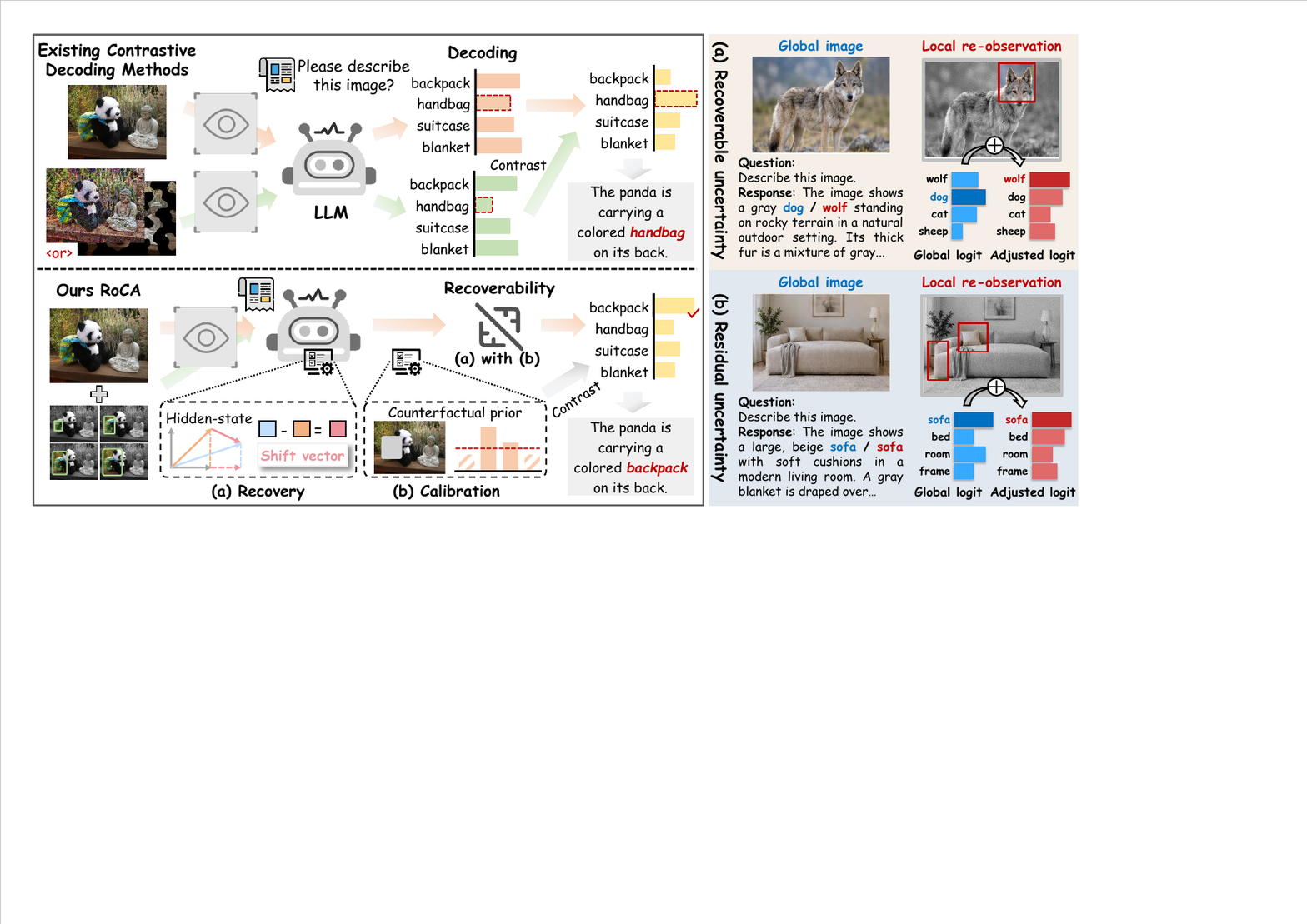}
	\vspace{-6mm}
	\caption{(left) Comparison of existing contrastive decoding methods versus our RoCA method that estimates recoverability to coordinate visual recovery and residual-uncertainty calibration . (right) Illustrations of motivation of RoCA: \textbf{heterogeneous recoverability of visual ambiguity}, where local re-observation can resolve some visual ambiguities (a), whereas others remain uncertain (b).}
	\label{fig_intro}
	\vspace{-7mm}
\end{figure}
Large vision-language models (LVLMs) \cite{qwenvl,dai2023instructblip,li2023blip,chen2024internvl,chen2023shikra,liu2024llavanext} have demonstrated impressive capabilities in multimodal understanding and generation. Despite these advances, they remain susceptible to object hallucination, generating semantically plausible descriptions that are unsupported by the visual input \cite{leng2024mitigating,an2025mitigating,zou2024look}. This problem becomes particularly pronounced when object-level evidence is ambiguous due to occlusion, low resolution, or semantic similarity. To improve visual faithfulness, existing training-free methods enhance visual representations \cite{zhao2026tell,jiang2025devils}, refine visual attention \cite{zhuang2025vasparse,yin2025clearsight,li2025hidden}, or suppress unreliable contextual information \cite{suo2025octopus,jiang2026breaking,favero2024multi}, as shown in Fig. \ref{fig_intro} (left). However, these methods primarily focus on revisiting visual inputs, refining or reusing visual features, or adjusting their influence on decoding \cite{Ha_2026_CVPR,sarkar2025mitigating,zhu2025ibd}, rather than explicitly assessing how much of the underlying ambiguity can be reliably resolved by the evidence emphasized through these interventions.

Crucially, revisiting or enhancing visual information does not by itself guarantee a reliable semantic correction. Focused observation may reveal discriminative features for visually similar objects, but insufficient evidence can repeat or enhance observations may still fail to establish a reliable semantic preference. In such cases, the decoder may still confidently favor contextually plausible but visually unsupported concepts. As illustrated in Fig.~\ref{fig_intro} (right), re-observing the wolf's facial features corrects an initial “dog” prediction to “wolf.” By contrast, the bed remains incorrectly identified as a “sofa” in the available view, even after re-observation of its pillows and side structure. These contrasting outcomes highlight the need to assess the corrective value of visual evidence before deciding how it should influence decoding. This raises the question: \textbf{How can an LVLM assess whether ambiguous visual evidence is reliably recoverable and adapt its decoding accordingly?}

To address this question, we trace how ambiguous object-level evidence affects semantic decisions and how the resulting bias evolves across decoder layers. Weakening object-specific evidence increases hallucination beyond matched background degradation, with the induced semantic discrepancy growing across decoder layers. Furthermore, at the output, greater visual uncertainty can coincide with stronger confidence in an incorrect concept, with such confidence shifts not fully explained by contextual-prior strength. This semantic overcommitment motivates examining whether additional visual evidence can restore support for the grounded concept. \textbf{Our key observation is that visual ambiguity exhibits heterogeneous recoverability: even instances with comparable initial ambiguity can exhibit substantially different gains from additional observations.} Under local re-observation, some objects regain support for the grounded concept, whereas others retain unsupported preferences across the examined views. Therefore, the decoding intervention should consequently depend on both current ambiguity and estimated recoverability, coordinating visual evidence recovery with calibration of unsupported semantic preferences.

Motivated by these findings, we propose Recover-or-Calibrate Ambiguity-Aware Decoding (RoCA), a training-free framework that uses estimated recoverability to coordinate visual recovery and counterfactual contrastive correction. RoCA first compares global and local predictions against a shared region-masked reference to assess relative visual support. Inspired by the value of information, it scores candidate re-observations by their entropy reduction and checks the selected view for stability under a mild perturbation. The resulting score provides an operational estimate of recovery potential. RoCA combines this estimate with current ambiguity to control two complementary interventions. Estimated recoverable uncertainty scales the injection of a counterfactual-relative local residual, with layer allocation determined by increasing global–local semantic discrepancy. Estimated residual uncertainty calibrates the recovered logits against the counterfactual reference, reducing preferences with insufficient relative visual support. We evaluate RoCA on representative LVLM architectures using multiple hallucination and multimodal benchmarks. The main contributions are summarized as follows:
\begin{itemize}
	\item We characterize the layer-wise semantic effects of weakened evidence and show that comparable visual ambiguity can coexist with substantially different recovery gains.
	\item We estimate the benefit of local re-observation from entropy reduction and verify the selected view with a mild perturbation. This estimate controls visual feature injection and contrastive correction.
	\item Experiments across three LVLM backbones and multiple object-hallucination and general-purpose benchmarks demonstrate improved visual faithfulness.
\end{itemize}

\section{Related Work}
\subsection{Large Vision-Language Models}
\vspace{-1mm}
Large vision-language models (LVLMs) integrate pretrained vision encoders with autoregressive language models through cross-modal interfaces. Representative architectures include BLIP-2~\cite{li2023blip} and InstructBLIP~\cite{dai2023instructblip}, which employ query-based transformers for vision-language alignment, and MiniGPT-4~\cite{zhu2024minigpt} and the LLaVA family~\cite{liu2023visual,liu2024improved}, which adopt lightweight projection modules, with LLaVA further leveraging large-scale visual instruction tuning. More recent models, including Qwen-VL~\cite{qwenvl}, InternVL~\cite{chen2024internvl}, and DeepSeek-VL~\cite{lu2024deepseek}, improve visual grounding, high-resolution perception, and multimodal reasoning through stronger visual representations. Despite these advances, LVLMs remain susceptible to hallucinations when object-level visual evidence is ambiguous. In particular, how such ambiguity affects semantic predictions across decoder layers remains insufficiently understood.

\vspace{-1mm}
\subsection{Hallucination Mitigation in LVLMs}
\vspace{-1mm}
Hallucination in LVLMs refers to semantically plausible generation that is inconsistent with the visual input, and has been associated with statistical biases, dominant linguistic priors, and insufficient visual grounding \cite{chen2024halc,an2025mitigating,liang2026envision}. Existing mitigation approaches broadly include optimization-based and training-free methods. The former improves visual faithfulness through preference alignment~\cite{yang2025mitigating} or model editing~\cite{yang2025nullu}, whereas the latter directly intervenes during inference. VCD~\cite{leng2024mitigating} contrasts predictions from original and distorted visual inputs, OPERA~\cite{huang2024opera} penalizes over-trusted token patterns during decoding, while HALC~\cite{chen2024halc} exploits adaptive focal grounding to acquire discriminative local visual evidence. More recent training-free approaches explore increasingly fine-grained visual interventions. AGLA~\cite{an2025mitigating} combines prompt-relevant local features with global visual information. AIR~\cite{zhu2026look} selectively reinforces visually relevant patches within the decoder, whereas PND~\cite{jiang2026breaking} constructs complementary positive and negative visual pathways to amplify grounded evidence. Wang et al. \cite{wang2026same} use Logit-Lens-based semantic consistency analysis to guide region masking for visual uncertainty.

These methods differ in how visual evidence is selected, enhanced, or contrasted, but the benefit of additional observation may vary considerably across ambiguous objects. A local view may resolve one ambiguous prediction while leaving another uncertain due to occlusion or visual similarity. Thus, stronger local evidence does not necessarily imply a more reliable semantic prediction and ambiguity alone cannot determine the benefit of further visual evidence. RoCA addresses this limitation by estimating recoverability from local re-observation and combining it with current ambiguity to guide recovery at ambiguity-amplifying decoder layers and contrastive calibration of residual uncertainty.


\section{From Visual Ambiguity to Hallucination}
In this section, we first formulate LVLM generation and characterize natural and induced visual ambiguity, and then describe our four key observations \textbf{Obs1--Obs4} in detail.
\subsection{Preliminaries and Visual Ambiguity}\label{pre}
\noindent\textbf{LVLM generation.} Given an image $v$ and a textual query $x$, an LVLM autoregressively generates $y=\{y_t\}_{t=1}^{T}$. The projected visual tokens $P(E_v(v))$ and textual tokens are processed by an $L$-layer language decoder. For a visual view $v^b$, let $h_t^{b,l}$ denote the hidden state at decoder layer $l$ and $z_t^{b,l}=W_{\mathrm{lm}}h_t^{b,l}$ the corresponding vocabulary logits. For final-layer logits, the layer index $L$ is omitted, giving $z_t^b\equiv z_t^{b,L}$. The next-token distribution is
\begin{equation}
	p_\theta(y_t\mid v^b,x,y_{<t})=\mathrm{Softmax}(z_t^{b,L}).
\end{equation}

\noindent\textbf{Object-level visual ambiguity.} For an annotated object $o=(R_o,c_o)$, visual ambiguity denotes weak or unstable evidence for distinguishing $c_o$ from plausible alternatives. We consider both naturally occurring ambiguity and ambiguity induced by controlled degradations. First, using a frozen CLIP encoder $G$ \cite{radford2021learning}, we identify the strongest absent-category confounder from the cropped region $r_o$ as $c_o^-=\arg\max_{c\notin\mathcal{C}(v)} s_G(r_o,c)$. Here, $\mathcal{C}(v)$ denotes the set of ground-truth categories in image $v$. Thus, we combine the semantic margin $M_o^{\mathrm{vis}}=s_G(r_o,c_o)-s_G(r_o,c_o^-)$ with the Jensen--Shannon disagreement across mild semantics-preserving transformations~\cite{hendrycks2019augmix} to obtain an intrinsic ambiguity score, computed entirely from $G$ (Appendix A.1). Second, to construct induced ambiguity, we apply the same degradation $\mathcal T_{d,\delta}$ to either the target region $R_o$ or an area-matched background region $R_o^{\mathrm{bg}}$: $v^{\mathrm{tar}}_{o,\delta}=\mathcal T_{d,\delta}(v;R_o)$ and $v^{\mathrm{bg}}_{o,\delta}=\mathcal T_{d,\delta}(v;R_o^{\mathrm{bg}})$, where $d$ and $\delta$ denote degradation type and severity. We consider Gaussian blur, resolution reduction, and occlusion at four severity levels (Appendix A.2). Together with the original image, these paired inputs isolate object-level evidence corruption from generic degradation.


\subsection{Weak Object-level Visual Evidence Increases Hallucination Risk}\label{32}
Let $H(v)$ denote a hallucination measure. The target- and background-induced increments are $\Delta H_{\mathrm{tar}}(\delta)=\mathbb{E}_o[H(v^{\mathrm{tar}}_{o,\delta})-H(v)]$ and $\Delta H_{\mathrm{bg}}(\delta)=\mathbb{E}_o[H(v^{\mathrm{bg}}_{o,\delta})-H(v)]$.
We define the causal ambiguity effect as
\begin{equation}
	\mathrm{CAE}(\delta)=\Delta H_{\mathrm{tar}}(\delta)-\Delta H_{\mathrm{bg}}(\delta),
\end{equation}
which controls the response to background degradation.
\begin{figure}[hbt]
	\centering
	\includegraphics[width=1\linewidth,trim=27 275 23 27,clip]{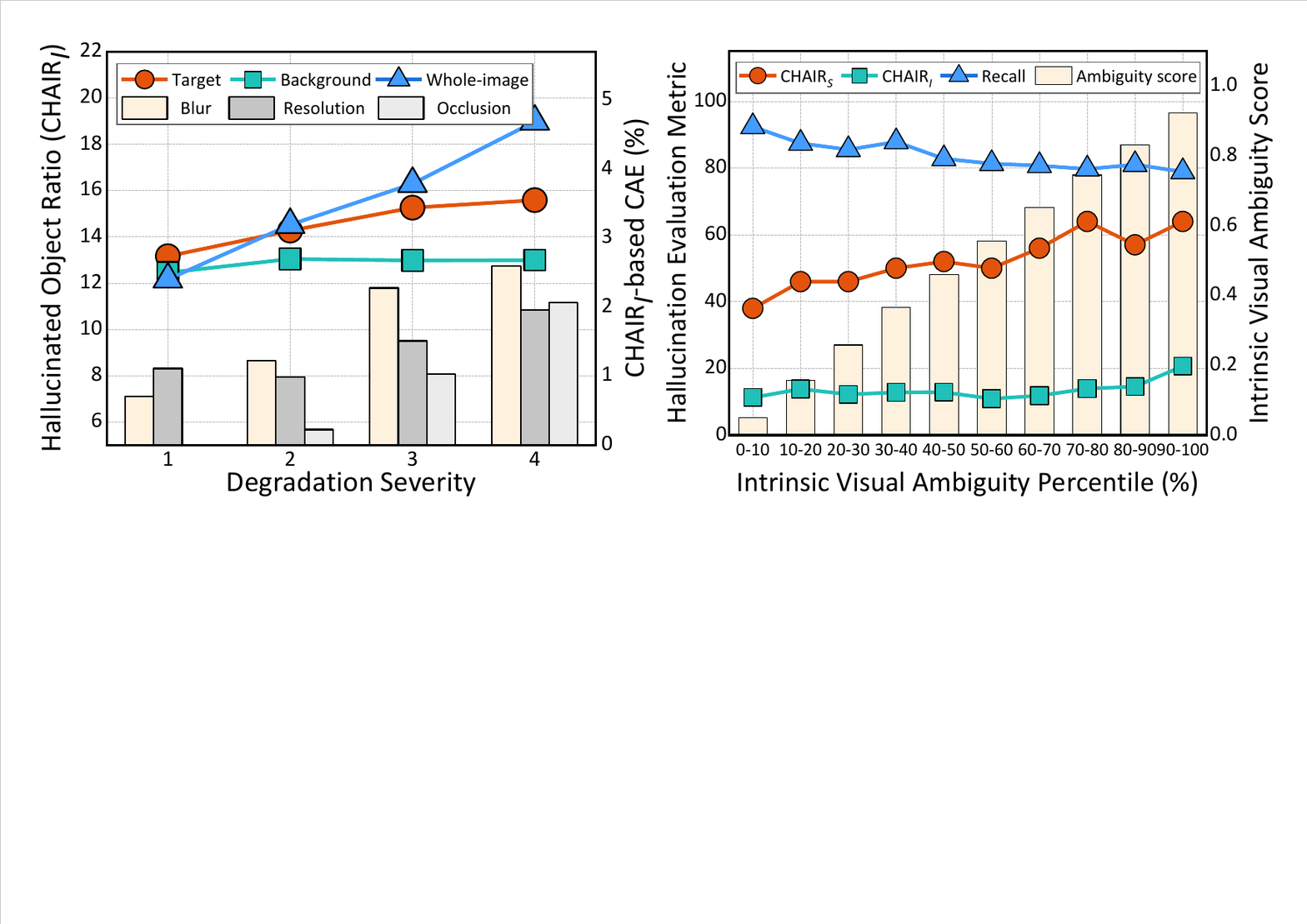}
	\vspace{-7mm}
	\caption{Weak visual evidence consistently increases hallucination. Target degradation yields positive CHAIR$_I$-based CAE (left). Higher intrinsic ambiguity correlates with more hallucination and lower object recall (right).}
	\label{fig_obs1}
	\vspace{-5mm}
\end{figure}

Fig.~\ref{fig_obs1} shows consistently larger hallucination increases under target-region degradation, with the gap widening as severity increases. Natural ambiguity follows the same trend: higher ambiguity increases CHAIR$_S$/CHAIR$_I$ and reduces grounded-object recall. Thus, weakening object-specific evidence increases hallucination risk (\textbf{Obs1}).

\subsection{Decoding Amplifies Visual Ambiguity-Induced Semantic Bias}
This section examines whether such ambiguity is merely propagated or further amplified during cross-modal decoding \cite{chuang2024dola}. To separate visual effects from divergent generation histories, we use two-pass paired probing. Standard generation first identifies a target decision step $t$; the same prefix $y_{<t}$ is then replayed under clean and ambiguity-modified views with teacher forcing~\cite{chen2024multi,williams1989learning}. Subsequent analyses use this protocol unless stated otherwise.

For $b\in\{\mathrm{cln},\mathrm{amb}\}$, define the layer-wise evidence margin between the ground-truth object and its confounder as
\begin{equation}
	\mathcal M_t^{b,l}(o)=z_t^{b,l}(c_o)-z_t^{b,l}(c_o^-).
\end{equation}

For multi-token categories, the score is the average autoregressive log-probability over constituent tokens. The ambiguity-induced evidence degradation is
\begin{equation}
	\mathcal G_t^l(o)=\mathcal M_t^{\mathrm{cln},l}(o)-\mathcal M_t^{\mathrm{amb},l}(o).
	\label{evidence}
\end{equation}

\begin{figure}[hbt]
	\vspace{-1mm}
	\centering
	\includegraphics[width=0.98\linewidth,trim=27 232 13 22,clip]{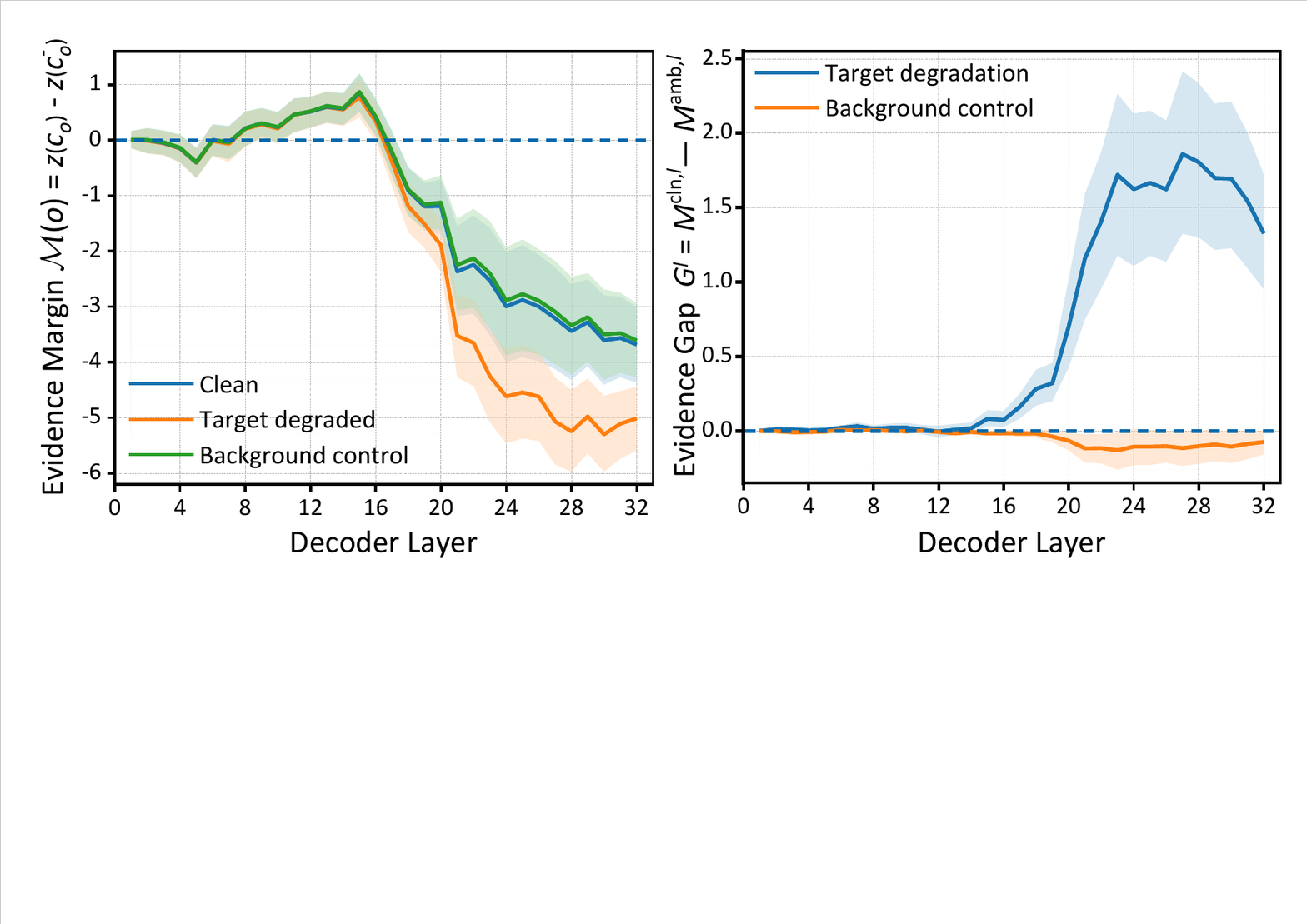}
	\vspace{-3mm}
	\caption{Layer-wise semantic amplification of visual ambiguity. Clean and degraded evidence margins increasingly diverge (left). The target-induced gap grows across decoder layers, while the background effect remains negligible (right).}
	\label{fig_obs2}
	\vspace{-2mm}
\end{figure}

Fig. \ref{fig_obs2} shows that clean and target-degraded inputs remain similar in early layers but diverge markedly from the middle layers onward, with degradation increasingly suppressing evidence for the grounded object. Meanwhile, the target-induced gap grows sharply in later layers, whereas the background gap remains negligible. Together, ambiguity is progressively amplified during decoding, weakening grounded evidence relative to competing concepts (\textbf{Obs2}).

\subsection{Visual Ambiguity Can Increase Confidence in Unsupported Predictions}

The preceding analysis shows that cross-modal decoding progressively amplifies visual ambiguity into a semantic evidence shift. We next characterize its manifestation at the output and examine the respective roles of visual uncertainty and contextual priors. For object $o$, we define the ambiguity-induced change in visual uncertainty as
\begin{equation}
	\Delta \mathcal U_o^{\mathrm{vis}}=\mathcal U_{o}^{\mathrm{amb},\mathrm{vis}}-\mathcal U_{o}^{\mathrm{cln},\mathrm{vis}}.
\end{equation}
where $\mathcal U_o^{\mathrm{vis}}=-\sum_c q_G(c\mid r_o)\log q_G(c\mid r_o)$ is the visual uncertainty of object $o$, and $q_G$ is defined in Appendix A.1. The relative preference for the unsupported concept is measured by the wrong-object confidence $\mathcal C_o^{b,l}=z_t^{b,l}(c_o^-)-z_t^{b,l}(c_o)$, with final-layer shift $\Delta\mathcal C_o^L=\mathcal C_o^{\mathrm{amb},L}-\mathcal C_o^{\mathrm{cln},L}$.

To examine how contextual priors relate to the confidence baseline and the ambiguity-induced shift, we estimate prior preference by masking $R_o$ while preserving the surrounding scene, query, and generation prefix:
\begin{equation}
	\mathcal P_o^{\mathrm{prior}}
	=z_t(c_o^-\mid v_{\setminus R_o},x,y_{<t})
	-z_t(c_o\mid v_{\setminus R_o},x,y_{<t}).
\end{equation}

\begin{figure}[hbt]
	\vspace{-2mm}
	\centering
	\includegraphics[width=1\linewidth,trim=18 324 146 16,clip]{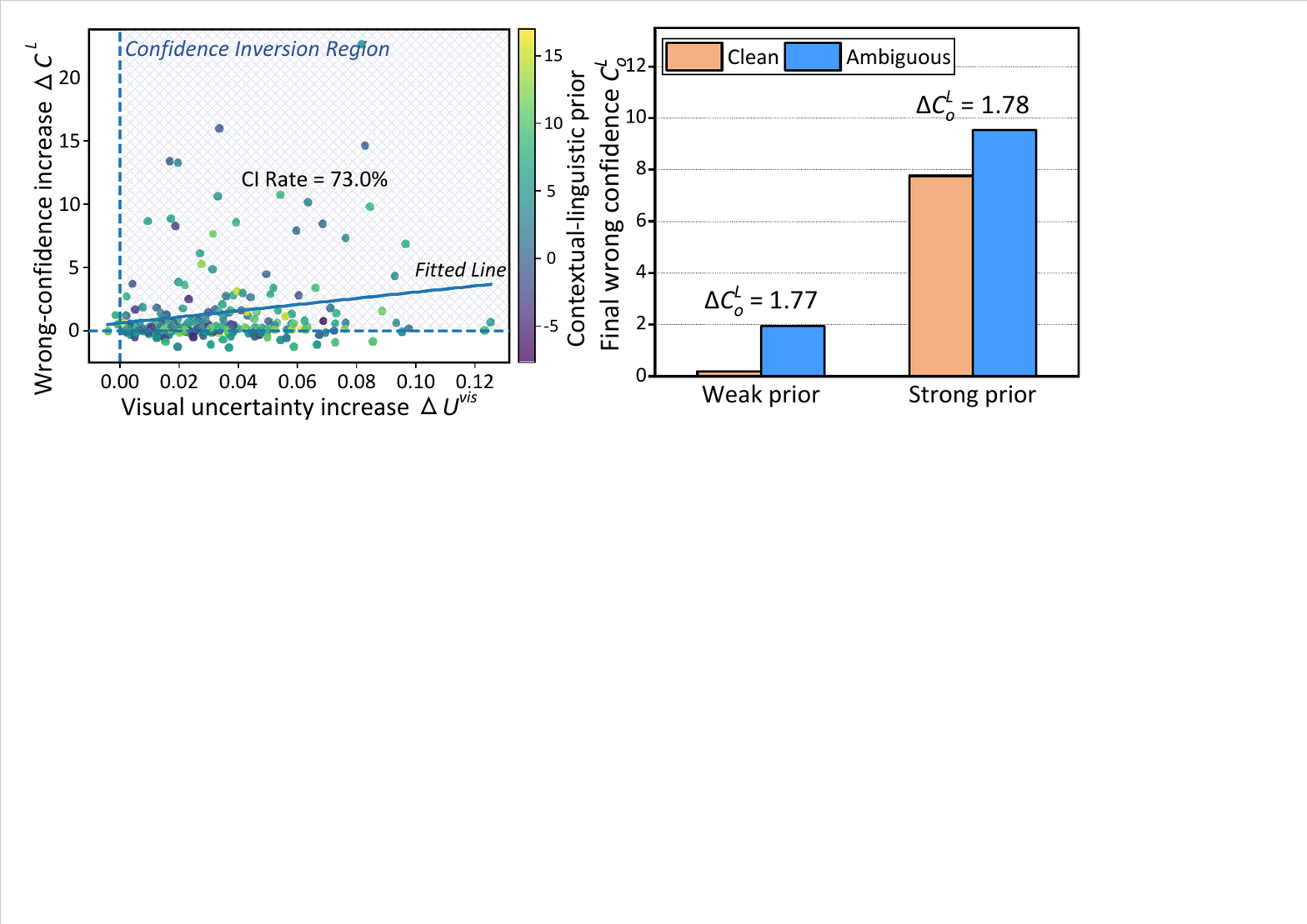}
	\vspace{-6mm}
	\caption{Visual-to-linguistic confidence inversion (left) and prior-shift decoupling (right).}
	\label{fig_obs3}
	\vspace{-4mm}
\end{figure}

Fig.~\ref{fig_obs3} reveals two complementary patterns. First, 73.0\% of hallucinated pairs satisfy both $\Delta\mathcal U_o^{\mathrm{vis}}>0$ and $\Delta\mathcal C_o^L>0$, indicating that greater visual uncertainty can coincide with a stronger relative preference for the unsupported concept. We term this visual-to-linguistic confidence inversion. Second, the weak- and strong-prior groups exhibit nearly identical confidence shifts (1.77 vs.\ 1.78), despite substantially different confidence baselines. This pattern indicates prior--shift decoupling across the examined groups: stronger contextual priors are associated with a higher confidence baseline, while the ambiguity-induced shift remains similar. These findings (\textbf{Obs3}) suggest that ambiguity shifts the prediction toward the unsupported concept, whereas contextual priors shape the baseline from which this shift occurs.

%
%

\subsection{Visual Ambiguity Exhibits Heterogeneous Recoverability}\label{35}
The previous section associates visual ambiguity with a semantic shift toward an unsupported concept and contextual priors with the confidence baseline. We next examine whether local re-observation can reverse this shift and whether ambiguity magnitude predicts its recoverability.

To probe the recoverability of visual ambiguity, we use object-centered local re-observation as a diagnostic intervention. For each ambiguous object, we construct local views $\{v_o^{(k)}\}_{k=1}^{K}$ with progressively expanded spatial context. Following the paired probing protocol, we keep the query $x$ and generation prefix $y_{<t}$ fixed across views and measure the final-layer wrong-object confidence as
\begin{equation}
	\mathcal C_{o,\mathrm{loc}}^{L,k}=z^{L}(c_o^-|v_o^{(k)},x,y_{<t})-z^{L}(c_o|v_o^{(k)},x,y_{<t}),
\end{equation}
We define the recovery gain as $\mathcal{R}_o=\mathcal{C}_{o}^{\mathrm{amb},L}-\min_k \mathcal{C}_{o,\mathrm{loc}}^{L,k}$. which measures the largest reduction in wrong-object confidence across the examined local views.

\begin{figure}[hbtp]
	\vspace{-2mm}
	\centering
	\includegraphics[width=0.475\linewidth,trim=15 110 200 20,clip]{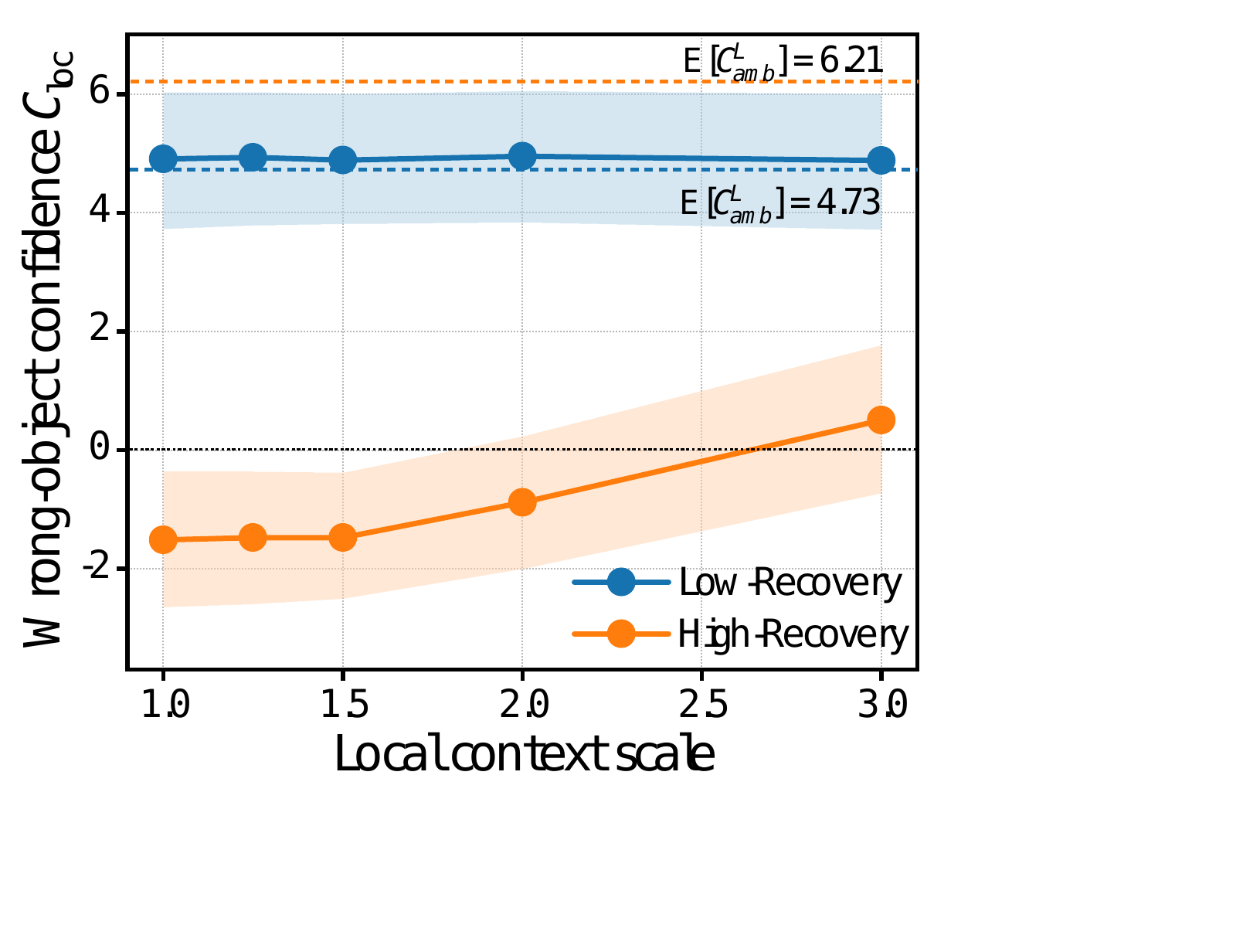}
	\hfill 	
	\includegraphics[width=0.514\linewidth,trim=7 8 5.5 4,clip]{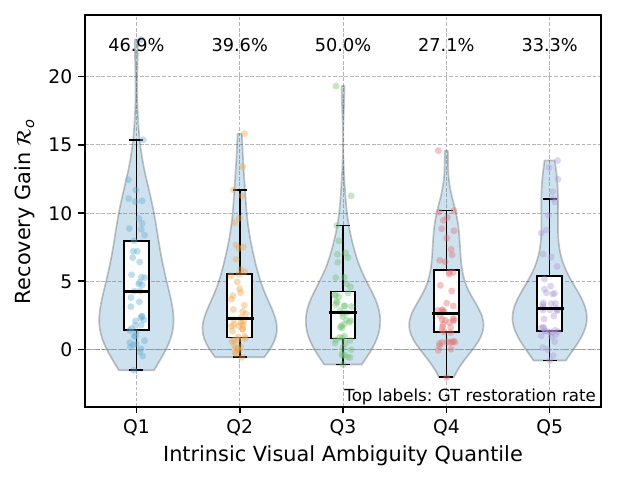}
	\vspace{-6mm}
	\caption{Heterogeneous recoverability of visual ambiguity. Local re-observation suppresses wrong-object confidence primarily in high-recovery cases (left). Recovery gains substantially overlap across ambiguity quantiles (right).}
	\label{fig_obs4}
	\vspace{-4mm}
\end{figure}

From Fig.~\ref{fig_obs4} (left), high-recovery samples markedly reduce wrong-object confidence and may restore the ground-truth preference, whereas low-recovery cases remain biased across context scales. The suppression also weakens as more surrounding context is introduced. These patterns suggest that the benefit of object-focused evidence \cite{chen2024halc,an2025mitigating,chen2025ict,pmlr_v267_park25c,jiang2026global,li2025visual} depends on whether the underlying semantic bias can be resolved through local re-observation. Fig.~\ref{fig_obs4} (right) further shows substantial overlap in recovery gains across five intrinsic ambiguity quantiles, with negligible correlation ($\rho$ = -0.026, $p$ = 0.689) and no significant group difference (Kruskal--Wallis $p$= 0.394). Thus, ambiguity magnitude alone provides little indication of recoverability in the examined samples. These findings (\textbf{Obs4}) reveal heterogeneous recoverability: some ambiguity-induced semantic shifts can be reversed through local re-observation, whereas others persist across the examined views.

\begin{figure*}[hbt]
	\vspace{-1mm}
	\centering
	\includegraphics[width=0.99\linewidth,trim=25 133 377 19,clip]{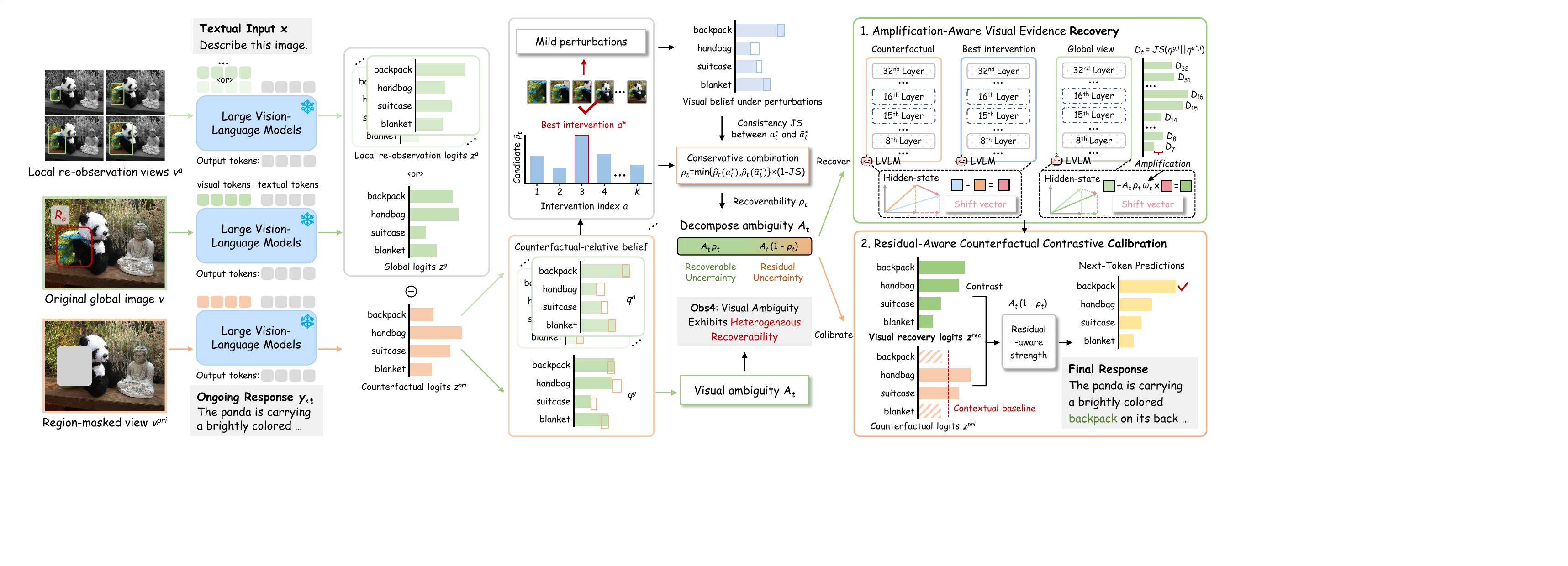}
	\vspace{-2mm}
	\caption{\textbf{Overview of the RoCA framework.} RoCA first assesses relative visual support against a shared region-masked reference. Then, it estimates recoverability across candidate local views. Combining ambiguity and recoverability yields complementary scores for recoverable and residual uncertainty. The former controls visual residual injection at layers with increasing global–local semantic discrepancy; the latter governs counterfactual contrastive calibration to mitigate unsupported semantic confidence.}
	\label{fig_flow}
	\vspace{-4mm}
\end{figure*}
\vspace{-1mm}
\subsection{Summary of Insights}
\vspace{-1mm}
In summary, \textbf{Obs1} identifies object-level visual ambiguity as a driver of hallucination; \textbf{Obs2} shows that its semantic effect is amplified in middle-to-late decoder layers; \textbf{Obs3} reveals confidence inversion and prior-shift decoupling; and \textbf{Obs4} demonstrates heterogeneous recoverability under local re-observation. Together, these findings motivate RoCA to (1) assess relative visual support against a shared counterfactual reference, and use estimated recoverability to (2) coordinate amplification-aware evidence recovery (3) with residual-aware contrastive calibration.

\section{Methodology}
In this section, \textbf{Obs4} motivates us to assess recovery potential separately from ambiguity magnitude and use both to guide decoding interventions. Therefore, we propose RoCA, as illustrated in Fig.~\ref{fig_flow}. Inspired by \textbf{Obs3}, RoCA estimates relative support by comparing global and local predictions against a shared region-masked counterfactual reference (Section~\ref{Counterfactual}). Then, we quantify recoverability via the counterfactual value of visual information (Section~\ref{cvoi}). Inspired by \textbf{Obs2--3}, RoCA selectively restores reliable visual evidence at ambiguity-amplifying layers and calibrates the residual uncertainty that remains unresolved via current ambiguity and estimated recoverability (Sections~\ref{Amplification}--\ref{Residual}).

\vspace{-1mm}
\subsection{Counterfactual Visual Evidence Decomposition}\label{Counterfactual}
Motivated by \textbf{Obs3}, we estimate visual contributions relative to a shared contextual baseline. At step $t$, let $R_t$ denote the region associated with the current semantic decision. Alongside the global view $v^g$, we construct a region-masked reference view $v_t^{\mathrm{pri}}$ by masking $R_t$ and object-centered re-observations $\{v_t^a\}_{a\in\mathcal A_t}$, where $K=|\mathcal{A}_t|$ denotes the number of candidate interventions. All branches share the query $x$ and prefix $y_{<t}$. Using the prior branch as a contextual anchor, we estimate the visual contribution of each branch $b\in\{g\}\cup\mathcal A_t$ through its logit difference:
\begin{equation}
	e_t^b(w)=z_t^b(w)-z_t^{\mathrm{pri}}(w).
\end{equation}

The resulting counterfactual-relative visual belief is
\begin{equation}
	q_t^b(w)=\frac{\exp(e_t^b(w)/\tau)}{\sum_{u\in V}\exp(e_t^b(u)/\tau)},w\in V, b\in\{g\}\cup\mathcal A_t,
	\label{belif}
\end{equation}
where $\tau>0$ controls the temperature. To describe semantic beliefs before and after re-observation, let $C_t\in\mathcal V$ denote the next-token semantic hypothesis, $\mathcal E_t$ the evidence underlying $q_t^g$, and $Z_t^a$ the additional evidence from re-observation $a$. We use $q_t^g$ and $q_t^a$ as operational surrogates for $p(C_t\mid\mathcal E_t)$ and $p(C_t\mid\mathcal E_t,Z_t^a)$, respectively.

\subsection{Counterfactual Value of Visual Information}\label{cvoi}
The preceding decomposition provides a counterfactual-relative measure of uncertainty in visual support. However, uncertainty alone does not indicate whether additional visual observations can resolve it. We therefore characterize recoverability via the expected value of visual information.

\noindent\textbf{Current visual ambiguity.} Let $C_t\in\mathcal V$ denote the next-token semantic hypothesis. We quantify ambiguity by the normalized entropy of the counterfactual-relative belief:
\begin{equation}
	A_t=\frac{H(q_t^g)}{\log V}\approx\frac{H(C_t\mid \mathcal{E}_t)}{\log V},
	\label{eq:ambiguity}
\end{equation}
where $A_t\in[0,1]$. Since $q_t^g$ is constructed relative to the shared counterfactual reference, $A_t$ serves as an operational measure of uncertainty in relative visual support.

\noindent\textbf{Visual intervention value.} Executing intervention $a$ reveals additional evidence $Z_t^a$ and updates the semantic belief from $p(C_t|\mathcal{E}_t)$ to $p(C_t|\mathcal{E}_t,Z_t^a)$. Its expected uncertainty reduction, conditioned on the current evidence, is
\begin{equation}
	\mathcal V_t(a)=H(C_t\mid \mathcal{E}_t)-\mathbb E_{z\sim p(Z_t^a\mid\mathcal{E}_t)}[H(C_t\mid\mathcal{E}_t,Z_t^a=z)].
	\label{voi}
\end{equation}

By the definition of conditional mutual information,
\begin{equation}
	\mathcal V_t(a)=I(C_t;Z_t^{a}\mid \mathcal{E}_t).
	\label{cmi}
\end{equation}

Hence, $\mathcal V_t(a)$ measures the amount of currently unresolved semantic uncertainty that can, in expectation, be explained by acquiring the additional visual observation $a$. This formulation yields a natural decomposition:
\begin{equation}
	H(C_t\mid \mathcal{E}_t)=\underbrace{I(C_t;Z_t^{a}\mid \mathcal{E}_t)}_{\text{recoverable uncertainty}}+\underbrace{H(C_t\mid \mathcal{E}_t,Z_t^{a})}_{\text{residual uncertainty}}.
	\label{eq:uncertainty_decomp}
\end{equation}
Here, this ideal decomposition motivates separating ambiguity into recoverable and residual components. In practice, RoCA uses a value-of-information-inspired recoverability.

\noindent\textbf{Selective recoverability verification.} Directly evaluating the expected information gain in Eq.~\eqref{voi} requires modeling the distribution of additional evidence. To reduce inference overhead, we separate candidate selection from reliability verification. For each $a\in\mathcal A_t$, we define a single-view score using the normalized positive entropy reduction:
\begin{equation}
	\label{eq:recoverability_est}
	\hat{\rho}_t(a)=\frac{[H(q_t^g)-H(q_t^a)]_+}{H(q_t^g)+\epsilon},a_t^*=\arg\max_{a\in\mathcal A_t}\hat{\rho}_t(a).
\end{equation}
where $\epsilon$ ensures numerical stability, $[x]_+=\max(x,0)$. Following the principle of adaptive resource allocation \cite{jamieson2016nonstochastic}, we verify only the selected intervention using a prescribed mild, semantics-preserving perturbation $\tilde a_t^*$, as follows:
\begin{equation}
	\label{verified_recoverability}
	\rho_t=\min\{\hat{\rho}_t(a_t^*),\hat{\rho}_t(\tilde a_t^*)\}(1-\frac{\mathrm{JS}(q_t^{a_t^*}\Vert q_t^{\tilde a_t^*})}{\log 2}).
\end{equation}
Here, the minimum retains the smaller entropy reduction across the two views, while the agreement factor penalizes inconsistent predictions. As an empirical recoverability proxy, the resulting $\rho_t\in[0,1]$ measures the stability of the observed uncertainty reduction under the prescribed verification view. Appendix B provides theoretical analyses of ideal recoverability and the deterministic verification rule.

%

\vspace{-1mm}

\subsection{Amplification-Aware Visual Evidence Recovery}\label{Amplification}
Section~\ref{cvoi} selects the intervention $a_t^*$ and computes its recoverability score $\rho_t$, yielding $A_t\rho_t$ as the estimated recoverable uncertainty. We next determine where to introduce the corresponding visual evidence. \textbf{Obs2} shows that the semantic effect of visual ambiguity is amplified across decoder layers. This motivates targeting layers that amplify the discrepancy between global and re-observed evidence.

For $b\in\{g,a_t^*\}$, we obtain layer-wise counterfactual-relative visual beliefs $q_t^{b,l}$ by applying Eq.~(\ref{belif}) with the same-layer counterfactual prior. Let $D_t^l=\mathrm{JS}(q_t^{g,l}\Vert q_t^{a_t^*,l})$. We use its positive layer-wise increment to locate further amplification rather than accumulated discrepancy:
\begin{equation}
	\omega_t^l =\frac{[D_t^l-D_t^{l-1}]_+}{\sum_{j=1}^{L}[D_t^j-D_t^{j-1}]_++\epsilon}, D_t^0=0.
	\label{eq:amplification_weight}
\end{equation}

To target the relative contribution of local re-observation, we construct a counterfactual-relative local residual and bound its norm by that of the global state:
\begin{equation}
	\begin{aligned}
		\overline{\Delta h}_t^{\mathrm{vis},l}
		&=\frac{\|h_t^{g,l}\|_2(h_t^{a_t^*,l}-h_t^{\mathrm{pri},l})}
		{\max\{\|h_t^{g,l}\|_2, \|h_t^{a_t^*,l}-h_t^{\mathrm{pri},l}\|_2\}}.
	\end{aligned}
	\label{eq:visual_residual}
\end{equation}

We define the bounded residual as zero when both norms vanish and inject it into the global branch:
\begin{equation}
	\tilde{h}_t^{g,l}
	=
	h_t^{g,l}
	+
	\alpha A_t\rho_t\omega_t^l
	\overline{\Delta h}_t^{\mathrm{vis},l},
	\label{visual_recovery}
\end{equation}
where $\alpha$ controls recovery strength. Thus, $A_t\rho_t$ controls the recovery magnitude, while $\omega_t^l$ allocates the counterfactual-relative local residual to layers exhibiting increasing global–local semantic discrepancy.

%

\vspace{-1mm}
\subsection{Residual-Aware Counterfactual Contrastive Calibration}\label{Residual}
\vspace{-1mm}
While visual recovery targets the operational recoverable component $A_t\rho_t$, contrastive calibration addresses the residual component $A_t(1-\rho_t)$. We use $A_t(1-\rho_t)$ as a residual-ambiguity score associated with the verified re-observation and use it to set the calibration strength.

Guided by \textbf{Obs3}, we use the region-masked reference as a contextual baseline for calibrating the recovered prediction. With the textual context held fixed, the recovered and counterfactual branches differ in their visual conditions. The resulting counterfactual-relative visual belief measures candidate support relative to the shared region-masked reference. We adapt the strength of this comparison to the estimated residual ambiguity:
\begin{equation}
	\lambda_t=1-\exp[-\beta A_t(1-\rho_t)],
\end{equation}
where $\beta>0$ controls the calibration strength. This design applies stronger prior correction when visual recovery is expected to leave more ambiguity, while reducing intervention when the ambiguity is largely resolved.

Let $z_t^{\mathrm{rec}}=W_{\mathrm{lm}}\tilde h_t^{g,L}$ and $p_t^{\mathrm{rec}}=\mathrm{Softmax}(z_t^{\mathrm{rec}})$ denote the recovered logits and distribution. We then calibrate the recovered logits against the counterfactual prior:
\begin{equation}
	\begin{aligned}
		z_t^*(w)&=
		\begin{cases}
				z_t^{{\mathrm{rec}}}(w)+\lambda_t(z_t^{rec}(w)-z_t^{\mathrm{pri}}(w)),
				& \text{if} \ w\in\mathcal{S}_t,\\
				-\infty, & \text{otherwise},
			\end{cases}\\
		\mathcal{S}_t&=\{w\in\mathcal V:p_t^{\mathrm{rec}}(w)\geq\eta\max_{u\in\mathcal V}p_t^{\mathrm{rec}}(u)\},\\
	\end{aligned}
\end{equation}

\begin{table*}[htbp]
	\vspace{-1mm}
	\centering
	\caption{Results on the POPE benchmark. For each split, Acc and F1 are averaged across MS-COCO, A-OKVQA, and GQA. ``Average" is the mean across Random, Popular, and Adversarial splits. The max new tokens is 16. Complete split-wise results are provided in E.1.}
	\vspace{-2mm}
	\definecolor{gain}{RGB}{45,125,45}
	\definecolor{loss}{RGB}{200,40,50}
	\definecolor{bestbg}{RGB}{224,241,230}
	\newcommand{\gainup}[1]{\scriptsize\textcolor{gain}{$\uparrow$#1}}
	\newcommand{\gaindown}[1]{\scriptsize\textcolor{gain}{$\downarrow$#1}}
	\newcommand{\lossup}[1]{\scriptsize\textcolor{loss}{$\uparrow$#1}}
	\newcommand{\lossdown}[1]{\scriptsize\textcolor{loss}{$\downarrow$#1}}
	\newcommand{\neutraldown}[1]{\scriptsize\textcolor{gray}{$\downarrow$#1}}
	\newcommand{\neutralup}[1]{\scriptsize\textcolor{gray}{$\uparrow$#1}}
	\newcommand{\best}[1]{\colorbox{bestbg}{#1}}
	\setlength{\tabcolsep}{1.9pt}
	\renewcommand{\arraystretch}{1.05}
	\scalebox{0.77}{
		\begin{tabular}{l|ccccccccccccccccccccccc}
			\cline{1-24}
			\multirow{3}{*}{Method} & \multicolumn{7}{c}{\rule{0pt}{2.6ex}LLaVA-1.5} & & \multicolumn{7}{c}{InstructBLIP} & & \multicolumn{7}{c}{Qwen-VL} \\
			\cline{2-8}\cline{10-16}\cline{18-24} & \multicolumn{3}{c}{Adversarial} & & \multicolumn{3}{c}{Average} & & \multicolumn{3}{c}{\rule{0pt}{2.6ex}Adversarial} & & \multicolumn{3}{c}{Average} & & \multicolumn{3}{c}{Adversarial} & & \multicolumn{3}{c}{Average} \\
			\cline{2-4}\cline{6-8}\cline{10-12}\cline{14-16}\cline{18-20}\cline{22-24} & Acc ↑ & & \rule{0pt}{2.6ex}F1 ↑ & & Acc ↑ & & F1 ↑ & & Acc ↑ & & F1 ↑ & & Acc ↑ & & F1 ↑ & & Acc ↑ & & F1 ↑ & & Acc ↑ & & F1 ↑ \\
			\cline{1-2}\cline{4-4}\cline{6-6}\cline{8-8}\cline{10-10}\cline{12-12}\cline{14-14}\cline{16-16}\cline{18-18}\cline{20-20}\cline{22-22}\cline{24-24} 
			\specialrule{0.5pt}{0pt}{0.8pt}
			\rowcolor{vanillagray}
			Vanilla
			& 76.89 \neutralup{0.00} & & 77.15 \neutralup{0.00}
			& & 80.78 \neutralup{0.00} & & 80.32 \neutralup{0.00}
			& & 73.73 \neutralup{0.00} & & 76.14 \neutralup{0.00}
			& & 77.06 \neutralup{0.00} & & 78.53 \neutralup{0.00}
			& & 80.90 \neutralup{0.00} & & 80.09 \neutralup{0.00}
			& & 83.69 \neutralup{0.00} & & 82.58 \neutralup{0.00} \\
			VCD \cite{leng2024mitigating}
			& 77.78 \gainup{0.89} & & 77.91 \gainup{0.76}
			& & 81.36 \gainup{0.58} & & 81.17 \gainup{0.85}
			& & 74.10 \gainup{0.37} & & 76.46 \gainup{0.32}
			& & 77.81 \gainup{0.75} & & 79.12 \gainup{0.59}
			& & 81.71 \gainup{0.81} & & 81.31 \gainup{1.22}
			& & 84.34 \gainup{0.65} & & 83.55 \gainup{0.97} \\
			OPERA \cite{huang2024opera}
			& 80.88 \gainup{3.99} & & 80.70 \gainup{3.55}
			& & 84.22 \gainup{3.44} & & 83.56 \gainup{3.24}
			& & 77.03 \gainup{3.30} & & 78.90 \gainup{2.76}
			& & 81.89 \gainup{4.83} & & 82.76 \gainup{4.23}
			& & 75.52 \lossdown{5.38} & & 74.59 \lossdown{5.50}
			& & 82.84 \lossdown{0.85} & & 81.73 \lossdown{0.85} \\
			ONLY \cite{wan2025only} & 76.78 \lossdown{0.11} & & 77.49 \gainup{0.34} & & 82.09 \gainup{1.31} & & 82.48 \gainup{2.16} & & 74.83 \gainup{1.10} & & 78.00 \gainup{1.86} & & 80.97 \gainup{3.91} & & 82.74 \gainup{4.21} & & 82.17 \gainup{1.27} & & 81.47 \gainup{1.38} & & 85.57 \gainup{1.88} & & 84.29 \gainup{1.71} \\
			AGLA \cite{an2025mitigating}
			& 81.13 \gainup{4.24} & & 81.36 \gainup{4.21}
			& & 84.94 \gainup{4.16} & & 84.58 \gainup{4.26}
			& & 77.29 \gainup{3.56} & & 79.16 \gainup{3.02}
			& & 82.15 \gainup{5.09} & & 82.94 \gainup{4.41}
			& & 80.72 \lossdown{0.18} & & 79.31 \lossdown{0.78}
			& & 83.21 \lossdown{0.48} & & 81.52 \lossdown{1.06} \\
			VAF \cite{yin2025clearsight} & 76.72 \lossdown{0.17} & & 79.14 \gainup{1.99}
			& & 81.66 \gainup{0.88} & & 83.05 \gainup{2.73}
			& & 75.48 \gainup{1.75} & & 77.73 \gainup{1.59}
			& & 79.32 \gainup{2.26} & & 80.68 \gainup{2.15}
			& & \textbf{83.52} \gainup{2.62} & & 81.38 \gainup{1.29}
			& & 85.19 \gainup{1.50} & & 83.25 \gainup{0.67} \\
			PND \cite{jiang2026breaking}
			& 81.33 \gainup{4.44} & & 81.80 \gainup{4.65}
			& & 85.16 \gainup{4.38} & & \textbf{85.65} \gainup{5.33}
			& & 77.15 \gainup{3.42} & & 79.10 \gainup{2.96}
			& & 82.19 \gainup{5.13} & & 83.00 \gainup{4.47}
			& & 81.47 \gainup{0.57} & & 79.36 \lossdown{0.73}
			& & 83.53 \lossdown{0.16} & & 81.55 \lossdown{1.03} \\
			\cline{1-24}
			\specialrule{0.5pt}{0pt}{0.8pt}
			\rowcolor{blue}
			Ours
			& \textbf{81.87} \gainup{4.98} & & \textbf{81.85} \gainup{4.70}
			& & \textbf{85.20} \gainup{4.42} & & 84.71 \gainup{4.39}
			& & \textbf{77.57} \gainup{3.84} & & \textbf{79.38} \gainup{3.24}
			& & \textbf{82.57} \gainup{5.51} & & \textbf{83.30} \gainup{4.77}
			& & 82.26 \gainup{1.36} & & \textbf{82.54} \gainup{2.45}
			& & \textbf{85.66} \gainup{1.97} & & \textbf{84.82} \gainup{2.24} \\
			\cline{1-24}
	\end{tabular}}
	\label{tab_pope_adv}
	\vspace{-4mm}
\end{table*}
\vspace{-2mm}
where $\eta\in(0,1]$ controls candidate filtering. The final distribution is
$p_\theta^\star(y_t\mid v,x,y_{<t})=\mathrm{Softmax}(z_t^\star)$.
The correction favors candidates supported more strongly under the recovered visual condition than under the counterfactual reference, with its strength determined by the estimated residual ambiguity. When the residual vanishes, the method reduces to the recovered distribution renormalized over $\mathcal S_t$.
\vspace{-0.5mm}
\subsection{Image-related Semantic Token Selection}\label{Object}
\vspace{-0.5mm}
To focus on the most-probable hallucination sources and optimize time efficiency, we adopt the image-related part-of-speech (POS) selection strategy of SumGD~\cite{min2025mitigating}. Specifically, a lightweight POS tagger identifies candidate tokens corresponding to nouns, proper nouns, adjectives, and numerals. RoCA is activated only at these positions, while other tokens follow standard decoding without additional local re-observation or counterfactual calibration. For explicit visual queries, we additionally activate RoCA at the initial answer decision to preserve visual grounding.

\section{Experiments}
\vspace{-2mm}
\subsection{Experimental Setup}
\noindent\textbf{LVLM backbones and baselines.}
We evaluate three LVLMs, including LLaVA-1.5 \cite{liu2024improved}, InstructBLIP \cite{dai2023instructblip}, and Qwen-VL \cite{qwenvl}. All models adopt their 7B versions. We further evaluate RoCA across additional architectures in Appendix E.6. We compare RoCA with other training-free methods, including VCD \cite{leng2024mitigating}, OPERA \cite{huang2024opera}, HALC \cite{chen2024halc}, ONLY \cite{wan2025only}, AGLA \cite{an2025mitigating}, VAF \cite{yin2025clearsight}, and PND \cite{jiang2026breaking}. 

\noindent\textbf{Implementation details.} 
We evaluate RoCA on three object-hallucination benchmarks, including CHAIR \cite{rohrbach2018object}, POPE \cite{li2023evaluating}, and AMBER \cite{wang2023amber}, as well as three general-purpose benchmarks including MME \cite{fu2026mme}, LLaVA-Bench \cite{liu2023visual}, and MMHal-Bench \cite{sun2024aligning}. More details can be found in Appendix C. For our proposed RoCA, we localize $R_t$ using semantic-anchor visual attention and construct multi-scale re-observations from the original-resolution image. A mild perturbation of the selected view enables reliability verification. Details are provided in Appendix D. Unless otherwise specified, we set $\tau$ = 0.1, $\alpha$ = 0.1, $\beta$ = 0.2, and $K$ = 3. Sensitivity analyses of these hyperparameters are provided in Appendix E. We set $\eta$ = 0.1 \cite{leng2024mitigating,chuang2024dola}. RoCA uses greedy decoding throughout our experiments. Competing methods follow their decoding configurations. 
\vspace{-1mm}
\subsection{Results on Object Hallucination Benchmarks}
\noindent\textbf{POPE evaluation.} 
Table \ref{tab_pope_adv} reports POPE results averaged across MS-COCO, A-OKVQA, and GQA. RoCA achieves the best results in 10 of the 12 comparisons, including the highest average accuracy across all three backbones. Compared with vanilla decoding, it improves average accuracy by 1.97–5.51 percentage points. Notably, the gains on the adversarial split indicate improved discrimination between visually grounded and contextually plausible hypotheses. Results support the effectiveness of selectively recovering reliable evidence while calibrating residual ambiguity.

\noindent\textbf{CHAIR evaluation.} 
Table \ref{tab_chair} shows that RoCA achieves the lowest $\text{CHAIR}_\textit{S}$ on all three backbones and the lowest $\text{CHAIR}_\textit{I}$ on LLaVA-1.5 and InstructBLIP among the compared methods. Compared with vanilla decoding, RoCA reduces $\text{CHAIR}_\textit{S}$/$\text{CHAIR}_\textit{I}$ by 7.6/2.5, 10.4/9.5, and 3.6/0.3 percentage points. Notably, RoCA further reduces $\text{CHAIR}_\textit{S}$ by 1.8, 1.2, and 1.2 percentage points over the strongest competing methods. These results complement POPE, supporting the effectiveness of recoverability-guided decoding beyond binary object-presence judgments.
\begin{table}[htbp]
	\vspace{-1mm}
	\centering
	\caption{Results on CHAIR \cite{rohrbach2018object} benchmark. The max new tokens is 128. We provide the latency comparison in Appendix E.}
	\vspace{-2mm}
	\definecolor{gain}{RGB}{45,125,45}
	\definecolor{loss}{RGB}{200,40,50}
	\definecolor{bestbg}{RGB}{224,241,230}
	\newcommand{\gainup}[1]{\footnotesize\textcolor{gain}{$\uparrow$#1}}
	\newcommand{\gaindown}[1]{\footnotesize\textcolor{gain}{$\downarrow$#1}}
	\newcommand{\lossup}[1]{\footnotesize\textcolor{loss}{$\uparrow$#1}}
	\newcommand{\lossdown}[1]{\footnotesize\textcolor{loss}{$\downarrow$#1}}
	\newcommand{\neutraldown}[1]{\footnotesize\textcolor{gray}{$\downarrow$#1}}
	\newcommand{\neutralup}[1]{\footnotesize\textcolor{gray}{$\uparrow$#1}}
	\newcommand{\best}[1]{\colorbox{bestbg}{#1}}
	\setlength{\tabcolsep}{1.1pt}
	\renewcommand{\arraystretch}{1.05}
	\scalebox{0.72}{
		\begin{tabular}{l|ccccccccccc}
			\cline{1-12}
			\multirow{2}{*}{Methods} & \multicolumn{3}{c}{\rule{0pt}{2.6ex}LLaVA-1.5} & & \multicolumn{3}{c}{InstructBLIP} & & \multicolumn{3}{c}{Qwen-VL} \\
			\cline{2-4}\cline{6-8}\cline{10-12} & \rule{0pt}{2.6ex}$\text{CHAIR}_\textit{S}\downarrow$ & & $\text{CHAIR}_\textit{I}\downarrow$ & & $\text{CHAIR}_\textit{S}\downarrow$ & & $\text{CHAIR}_\textit{I}\downarrow$ & & $\text{CHAIR}_\textit{S}\downarrow$ & & $\text{CHAIR}_\textit{I}\downarrow$ \\
			\cline{1-12}
			\specialrule{0.5pt}{0pt}{0.8pt}
			\rowcolor{vanillagray}
			Vanilla
			& 55.0 \neutraldown{0.0} & & 16.3 \neutraldown{0.0}
			& & 56.0 \neutraldown{0.0} & & 23.4 \neutraldown{0.0}
			& & 47.8 \neutraldown{0.0} & & 12.9 \neutraldown{0.0} \\
			VCD \cite{leng2024mitigating} 
			& 54.2 \gaindown{0.8} & & 16.7 \lossup{0.4}
			& & 54.6 \gaindown{1.4} & & 16.2 \gaindown{7.2}
			& & 49.6 \lossup{1.8} & & 13.6 \lossup{0.7} \\
			HALC \cite{chen2024halc}
			& 51.0 \gaindown{4.0} & & 14.8 \gaindown{1.5}
			& & 53.8 \gaindown{2.2} & & 15.7 \gaindown{7.7}
			& & 49.6 \lossup{1.8} & & 15.4 \lossup{2.5} \\
			ONLY \cite{wan2025only} 
			& 49.8 \gaindown{5.2} & & 14.3 \gaindown{2.0}
			& & 52.2 \gaindown{3.8} & & 15.5 \gaindown{7.9}
			& & 48.0 \lossup{0.2} & & 14.3 \lossup{1.4} \\
			AGLA \cite{an2025mitigating} 
			& 52.4 \gaindown{2.6} & & 14.4 \gaindown{1.9}
			& & 46.8 \gaindown{9.2} & & 14.4 \gaindown{9.0}
			& & 45.4 \gaindown{2.4} & & \textbf{12.5} \gaindown{0.4} \\
			VAF \cite{yin2025clearsight} 
			& 50.1 \gaindown{4.9} & & 14.2 \gaindown{2.1}
			& & 53.4 \gaindown{2.6} & & 15.1 \gaindown{8.3}
			& & 48.7 \lossup{0.9} & & 14.4 \lossup{1.5} \\
			PND \cite{jiang2026breaking} 
			& 49.2 \gaindown{5.8} & & 14.2 \gaindown{2.1}
			& & 55.4 \gaindown{0.6} & & 16.5 \gaindown{6.9}
			& & 47.6 \gaindown{0.2} & & 12.6 \gaindown{0.3} \\
			\cline{1-12}
			\specialrule{0.5pt}{0pt}{0.8pt}
			\rowcolor{blue}
			Ours 
			& \textbf{47.4} \gaindown{7.6} & & \textbf{13.8} \gaindown{2.5}
			& & \textbf{45.6} \gaindown{10.4} & & \textbf{13.9} \gaindown{9.5}
			& & \textbf{44.2} \gaindown{3.6} & & 12.6 \gaindown{0.3} \\
			\cline{1-12}
	\end{tabular}}
	\label{tab_chair}
	\vspace{-2mm}
\end{table}

\noindent\textbf{AMBER evaluation.}
Table~\ref{tab_AMBER} shows that RoCA reduces generative hallucination and improves discriminative performance across all three backbones. On the generative task, $\text{CHAIR}_\textit{I}$ decreases by 0.4–0.5 points. Cover increases on LLaVA-1.5 and Qwen-VL, with a 0.1-point decrease on InstructBLIP. On the discriminative task, Acc and F1 improve by 0.9–1.4 and 1.0–1.3 points, respectively. These results suggest that RoCA improves visual faithfulness while largely preserving coverage of grounded objects.
\begin{table}[htbp]
	\vspace{-1mm}
	\centering
	\caption{Results on AMBER benchmark. The settings for the generative and discriminative tasks follow CHAIR and POPE.}
	\vspace{-2.5mm}
	\definecolor{gain}{RGB}{45,125,45}
	\definecolor{loss}{RGB}{200,40,50}
	\definecolor{bestbg}{RGB}{224,241,230}
	\newcommand{\gainup}[1]{\footnotesize\textcolor{gain}{$\uparrow$#1}}
	\newcommand{\gaindown}[1]{\footnotesize\textcolor{gain}{$\downarrow$#1}}
	\newcommand{\lossup}[1]{\footnotesize\textcolor{loss}{$\uparrow$#1}}
	\newcommand{\lossdown}[1]{\footnotesize\textcolor{loss}{$\downarrow$#1}}
	\newcommand{\neutraldown}[1]{\footnotesize\textcolor{gray}{$\downarrow$#1}}
	\newcommand{\neutralup}[1]{\footnotesize\textcolor{gray}{$\uparrow$#1}}
	\newcommand{\best}[1]{\colorbox{bestbg}{#1}}
	\setlength{\tabcolsep}{4pt}
	\renewcommand{\arraystretch}{1.1}
	\scalebox{0.78}{
	\begin{tabular}{lcccccccc}
		\cline{1-9}
		\multirow{2}{*}{Model} & \multirow{2}{*}{Method} & \multicolumn{3}{c}{Generative\rule{0pt}{2.6ex}} & & \multicolumn{3}{c}{Discriminative} \\
		\cline{3-5}\cline{7-9} & & $\text{CHAIR}_\textit{I}\downarrow$\rule{0pt}{2.6ex} & & Cover$\uparrow$ & & Acc$\uparrow$ & & F1$\uparrow$ \\
		\specialrule{0.5pt}{0pt}{0.8pt}
		\rowcolor{vanillagray}
		\multirow{2}{*}{\cellcolor{white}LLaVA-1.5} 
		& Vanilla 
		& 6.6 \neutraldown{0.0} & & 49.5 \neutralup{0.0}
		& & 72.0 \neutralup{0.0} & & 74.8 \neutralup{0.0} \\
		& RoCA
		& \textbf{6.1} \gaindown{0.5}
		& & \textbf{50.3} \gainup{0.8}
		& & \textbf{72.9} \gainup{0.9}
		& & \textbf{75.8} \gainup{1.0} \\
		\cline{1-9}
		\specialrule{0.5pt}{0pt}{0.8pt}
		\rowcolor{vanillagray}
		\multirow{2}{*}{\cellcolor{white}InstructBLIP} 
		& Vanilla
		& 7.2 \neutraldown{0.0} & & 53.7 \neutralup{0.0}
		& & 75.9 \neutralup{0.0} & & 81.4 \neutralup{0.0} \\
		& RoCA
		& \textbf{6.8} \gaindown{0.4} & & 53.6 \lossdown{0.1}
		& & \textbf{77.3} \gainup{1.4}
		& & \textbf{82.7} \gainup{1.3} \\
		\cline{1-9}
		\specialrule{0.5pt}{0pt}{0.8pt}
		\rowcolor{vanillagray}
		\multirow{2}{*}{\cellcolor{white}Qwen-VL} 
		& Vanilla
		& 7.0 \neutraldown{0.0} & & 53.6 \neutralup{0.0}
		& & 81.4 \neutralup{0.0} & & 85.5 \neutralup{0.0} \\
		& RoCA
		& \textbf{6.5} \gaindown{0.5}
		& & \textbf{54.5} \gainup{0.9}
		& & \textbf{82.7} \gainup{1.3}
		& & \textbf{86.6} \gainup{1.1} \\
		\cline{1-9}
	\end{tabular}}
	\label{tab_AMBER}
	\vspace{-3mm}
\end{table}

\subsection{Results on General-purpose Benchmarks}
\noindent\textbf{MME evaluation.}
Table~\ref{tab_mmeA} shows that RoCA achieves the highest overall score across all three backbones, outperforming the strongest competing methods by 14.36, 15.39, and 29.45 points, respectively. These results demonstrate that RoCA improves overall multimodal performance, with particularly strong gains in perception despite some backbone-dependent variation in cognition. Detailed results are provided in Appendix E.2.
\begin{table}[htbp]
	\vspace{-2mm}
	\centering
	\caption{Results on MME benchmark.}
	\vspace{-2.5mm}
	\definecolor{gain}{RGB}{45,125,45}
	\definecolor{loss}{RGB}{200,40,50}
	\definecolor{bestbg}{RGB}{224,241,230}
	\newcommand{\gainup}[1]{\footnotesize\textcolor{gain}{$\uparrow$#1}}
	\newcommand{\gaindown}[1]{\footnotesize\textcolor{gain}{$\downarrow$#1}}
	\newcommand{\lossup}[1]{\footnotesize\textcolor{loss}{$\uparrow$#1}}
	\newcommand{\lossdown}[1]{\footnotesize\textcolor{loss}{$\downarrow$#1}}
	\newcommand{\neutraldown}[1]{\footnotesize\textcolor{gray}{$\downarrow$#1}}
	\newcommand{\neutralup}[1]{\footnotesize\textcolor{gray}{$\uparrow$#1}}
	\newcommand{\best}[1]{\colorbox{bestbg}{#1}}
	\setlength{\tabcolsep}{3.7pt}
	\renewcommand{\arraystretch}{1.05}
	\scalebox{0.78}{
		\begin{tabular}{l|llllllll}
			\cline{1-9}
			\multirow{2}{*}{Methods} & \multicolumn{2}{c}{LLaVA-1.5\rule{0pt}{2.6ex}} &       & \multicolumn{2}{c}{InstructBLIP} &       & \multicolumn{2}{c}{Qwen-VL} \\
			\cline{2-3}\cline{5-6}\cline{8-9}  & \multicolumn{1}{c}{Score$\uparrow$\rule{0pt}{2.6ex}} & \multicolumn{1}{c}{$\Delta$}     &       & \multicolumn{1}{c}{Score$\uparrow$} & \multicolumn{1}{c}{$\Delta$}   &       & \multicolumn{1}{c}{Score$\uparrow$} & \multicolumn{1}{c}{$\Delta$} \\
			\cline{1-9}
			\specialrule{0.5pt}{0pt}{0.8pt}
			\rowcolor{vanillagray}
			Vanilla 
			& 1651.62 & \neutralup{0.00}
			& & 1379.79 & \neutralup{0.00}
			& & 1775.10 & \neutralup{0.00} \\
			VCD \cite{leng2024mitigating} 
			& 1637.33 & \lossdown{14.29}
			& & 1452.10 & \gainup{72.31}
			& & 1801.83 & \gainup{26.73} \\
			OPERA \cite{huang2024opera}
			& 1800.59 & \gainup{148.97}
			& & 1498.72 & \gainup{118.93}
			& & 1889.85 & \gainup{114.75} \\
			ONLY \cite{wan2025only}  
			& 1779.33 & \gainup{127.71}
			& & 1593.57 & \gainup{213.78}
			& & 1883.55 & \gainup{108.45} \\
			AGLA \cite{an2025mitigating}  
			& 1782.14 & \gainup{130.52}
			& & 1538.46 & \gainup{158.67}
			& & 1864.59 & \gainup{89.49} \\
			VAF \cite{yin2025clearsight}   
			& 1821.92 & \gainup{170.30}
			& & 1474.76 & \gainup{94.97}
			& & 1845.52 & \gainup{70.42} \\
			PND \cite{jiang2026breaking}
			& 1724.79 & \gainup{73.17}
			& & 1569.23 & \gainup{189.44}
			& & 1918.65 & \gainup{143.55} \\
			\specialrule{0.5pt}{0pt}{0.8pt}
			\rowcolor{blue}
			RoCA (Ours)
			& \textbf{1836.28} & \gainup{184.66}
			& & \textbf{1608.96} & \gainup{229.17}
			& & \textbf{1948.10} & \gainup{173.00} \\
			\cline{1-9}
	\end{tabular}}
	\label{tab_mmeA}
	\vspace{-1.5mm}
\end{table}

\noindent\textbf{LLaVA-Bench evaluation.}
Table~\ref{tab_llava_bench} shows that RoCA improves both GPT-4o-rated accuracy and detailedness across all three backbones. Accuracy increases by 0.37–1.46 points, and detailedness by 0.27–0.48 points. These joint improvements suggest that RoCA enhances response faithfulness while preserving descriptive richness.
\begin{table}[htbp]
	\vspace{-1mm}
	\centering
	\caption{GPT-4o-aided evaluation on LLaVA-Bench. Higher accuracy and detailedness (Detail.) indicate better performance.}
	\vspace{-2mm}
	\definecolor{gain}{RGB}{45,125,45}
	\definecolor{loss}{RGB}{200,40,50}
	\definecolor{bestbg}{RGB}{224,241,230}
	\newcommand{\gainup}[1]{\footnotesize\textcolor{gain}{$\uparrow$#1}}
	\newcommand{\gaindown}[1]{\footnotesize\textcolor{gain}{$\downarrow$#1}}
	\newcommand{\lossup}[1]{\footnotesize\textcolor{loss}{$\uparrow$#1}}
	\newcommand{\lossdown}[1]{\footnotesize\textcolor{loss}{$\downarrow$#1}}
	\newcommand{\neutraldown}[1]{\footnotesize\textcolor{gray}{$\downarrow$#1}}
	\newcommand{\neutralup}[1]{\footnotesize\textcolor{gray}{$\uparrow$#1}}
	\newcommand{\best}[1]{\colorbox{bestbg}{#1}}
	\setlength{\tabcolsep}{2.4pt}
	\renewcommand{\arraystretch}{1.05}
	\scalebox{0.75}{
		\begin{tabular}{l|cccccccc}
			\cline{1-9}
			\multirow{2}{*}{Methods} & \multicolumn{2}{c}{LLaVA-1.5\rule{0pt}{2.6ex}} &       & \multicolumn{2}{c}{InstructBLIP} &       & \multicolumn{2}{c}{Qwen-VL} \\
			\cline{2-3}\cline{5-6}\cline{8-9}          & Acc. ↑\rule{0pt}{2.6ex} & Detail. ↑ &       & Acc. ↑ & Detail. ↑ &       & Acc. ↑ & Detail. ↑ \\
			\cline{1-9}
			\specialrule{0.5pt}{0pt}{0.8pt}
			\rowcolor{vanillagray}
			Vanilla
			& 4.46 \neutralup{0.00} & 4.59 \neutralup{0.00}
			& & 5.19 \neutralup{0.00} & 4.36 \neutralup{0.00}
			& & 4.11 \neutralup{0.00} & 2.85 \neutralup{0.00} \\
			RoCA
			& \textbf{5.92} \gainup{1.46} & \textbf{5.07} \gainup{0.48}
			& & \textbf{5.56} \gainup{0.37} & \textbf{4.63} \gainup{0.27}
			& & \textbf{4.87} \gainup{0.76} & \textbf{3.16} \gainup{0.31} \\
			\cline{1-9}
	\end{tabular}}
	\label{tab_llava_bench}
	\vspace{-1mm}
\end{table}

\begin{figure}[hbt]
	\vspace{-1mm}
	\centering
	\includegraphics[width=1\linewidth,trim=18 18 18 18,clip]{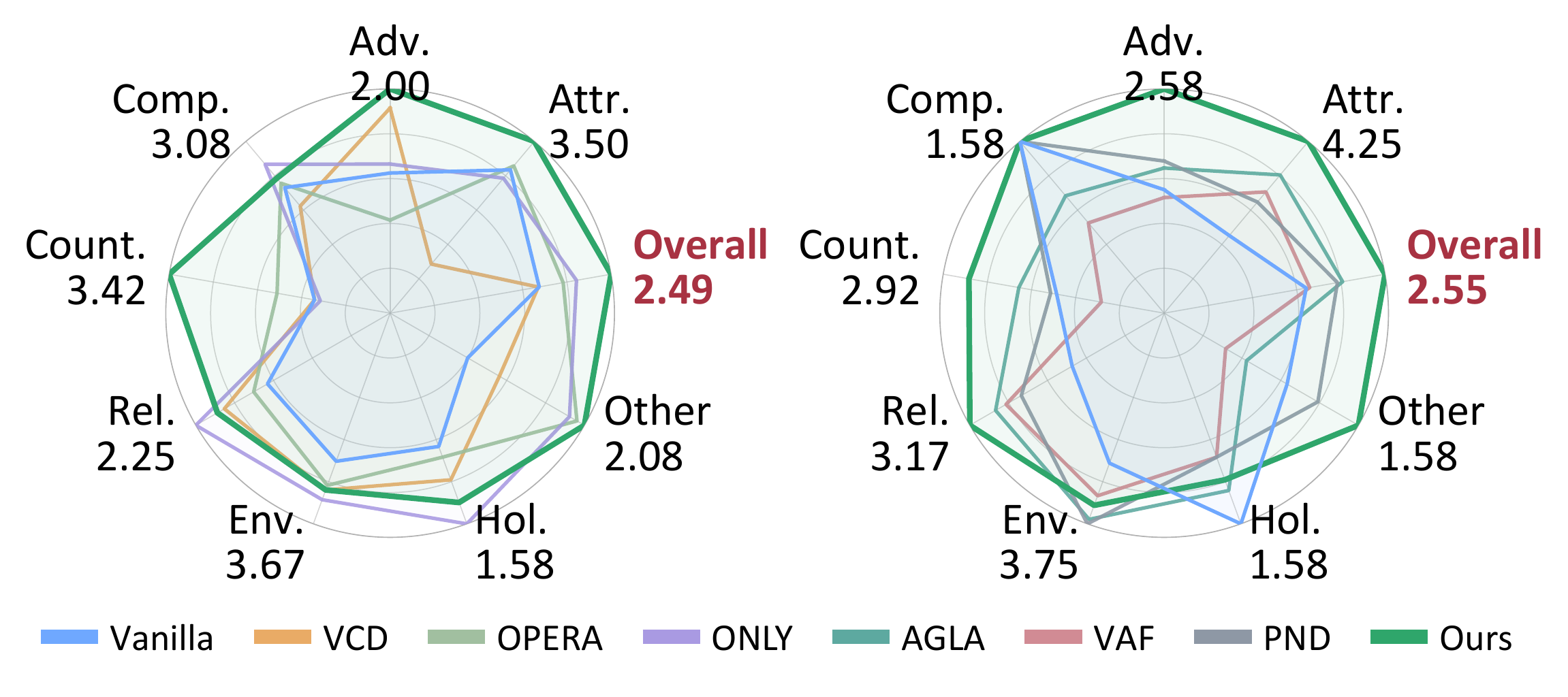}
	\vspace{-6mm}
	\caption{Performance comparison on MMHal-Bench on LLaVA-1.5 (left) and InstructBLIP (right).}
	\label{fig_MMHal}
	\vspace{-1mm}
\end{figure}

\noindent\textbf{MMHal-Bench evaluation.} 
Fig.~\ref{fig_MMHal} shows that RoCA achieves overall scores of 2.49 and 2.55 on LLaVA-1.5 and InstructBLIP. Compared with existing decoding methods, RoCA exhibits particularly strong performance in adversarial and attribute-related questions, while remaining competitive across counting, spatial relations, and other categories. The complete results are provided in Appendix E.3.

\noindent\textbf{Qualitative analysis.} 
We further provide qualitative comparisons across CHAIR, LLaVA-Bench, and MMHal-Bench in Appendix E.4. In these examples, RoCA avoids unsupported object mentions while retaining salient scene details; it also yields more visually grounded answers in object-counting and numerical-recognition cases.

\subsection{Ablation Studies}
\vspace{-1mm}
\noindent\textbf{Key component ablation.} Table~\ref{tab_abs} examines the contributions of visual recovery, residual calibration, and recoverability allocation. Removing either recovery or calibration consistently degrades performance, confirming their complementary roles. Moreover, Shuffled $\rho$ performs worse than Fixed $\rho$, supporting instance-specific recoverability estimates for coordinating the two interventions. Further analyses in Appendix E.7 examine whether estimated recoverability predicts actual recovery gains, how amplification-aware injection affects layer-wise visual evidence, and why residual calibration complements visual recovery.
\begin{table}[htbp]
	\vspace{-1mm}
	\centering
	\caption{Ablation study of RoCA components and recoverability allocation on POPE-COCO (Adversarial), CHAIR, and MME.}
	\vspace{-1mm}
	\definecolor{gain}{RGB}{45,125,45}
	\definecolor{loss}{RGB}{200,40,50}
	\definecolor{bestbg}{RGB}{224,241,230}
	\newcommand{\gainup}[1]{\scriptsize\textcolor{gain}{$\uparrow$#1}}
	\newcommand{\gaindown}[1]{\scriptsize\textcolor{gain}{$\downarrow$#1}}
	\newcommand{\lossup}[1]{\scriptsize\textcolor{loss}{$\uparrow$#1}}
	\newcommand{\lossdown}[1]{\scriptsize\textcolor{loss}{$\downarrow$#1}}
	\newcommand{\neutraldown}[1]{\scriptsize\textcolor{gray}{$\downarrow$#1}}
	\newcommand{\neutralup}[1]{\scriptsize\textcolor{gray}{$\uparrow$#1}}
	\newcommand{\best}[1]{\colorbox{bestbg}{#1}}
	\setlength{\tabcolsep}{2.6pt}
	\renewcommand{\arraystretch}{1.05}
	\scalebox{0.73}{
		\begin{tabular}{l|ccccl}
			\cline{1-6}
			\multirow{2}{*}{Model Variants} & \multicolumn{2}{c}{POPE-COCO\rule{0pt}{2.6ex}} & \multicolumn{2}{c}{CHAIR} & \multicolumn{1}{c}{MME} \\
			\cline{2-6}          & \multicolumn{1}{c}{Acc ↑\rule{0pt}{2.6ex}}   & \multicolumn{1}{c}{F1 ↑}    & \multicolumn{1}{c}{$\text{CHAIR}_\textit{S}\downarrow$} & \multicolumn{1}{c}{$\text{CHAIR}_\textit{I}\downarrow$} & \multicolumn{1}{c}{Total score} \\
			\cline{1-6}
			\specialrule{0.5pt}{0pt}{0.8pt}
			\rowcolor{blue}
			\textbf{RoCA (ours)}  
			& \textbf{84.77} \gainup{4.97}
			& \textbf{83.30} \gainup{4.79}
			& \textbf{47.4} \gaindown{7.6}
			& \textbf{13.8} \gaindown{2.5}
			& \textbf{1836.28} \gainup{184.66} \\
			w/o Recovery 
			& 83.93 \gainup{4.13}
			& 82.40 \gainup{3.89}
			& 48.6 \gaindown{6.4}
			& 14.1 \gaindown{2.2}
			& 1822.31 \gainup{170.69} \\
			w/o Calibration 
			& 84.13 \gainup{4.33}
			& 82.72 \gainup{4.21}
			& 48.8 \gaindown{6.2}
			& 13.9 \gaindown{2.4}
			& 1819.84 \gainup{168.22} \\
			\rowcolor{vanillagray}
			Vanilla
			& 79.80 \neutralup{0.00}
			& 78.51 \neutralup{0.00}
			& 55.0 \neutraldown{0.0}
			& 16.3 \neutraldown{0.0}
			& 1651.62 \neutralup{0.00} \\
			\cline{1-6}
			w/ Fixed-$\rho$\rule{0pt}{2.6ex} 
			& 84.23 \gainup{4.43}
			& 82.82 \gainup{4.31}
			& 48.2 \gaindown{6.8}
			& 14.3 \gaindown{2.0}
			& 1825.83 \gainup{174.21} \\
			w/ Shuffled-$\rho$ 
			& 83.87 \gainup{4.07}
			& 82.50 \gainup{3.99}
			& 49.4 \gaindown{5.6}
			& 14.7 \gaindown{1.6}
			& 1812.01 \gainup{160.39} \\
			\cline{1-6}
	\end{tabular}}
	\label{tab_abs}
	\vspace{-1mm}
\end{table}

\begin{figure}[hbt]
	\centering
	\includegraphics[width=0.95\linewidth,trim=18 300 248 22,clip]{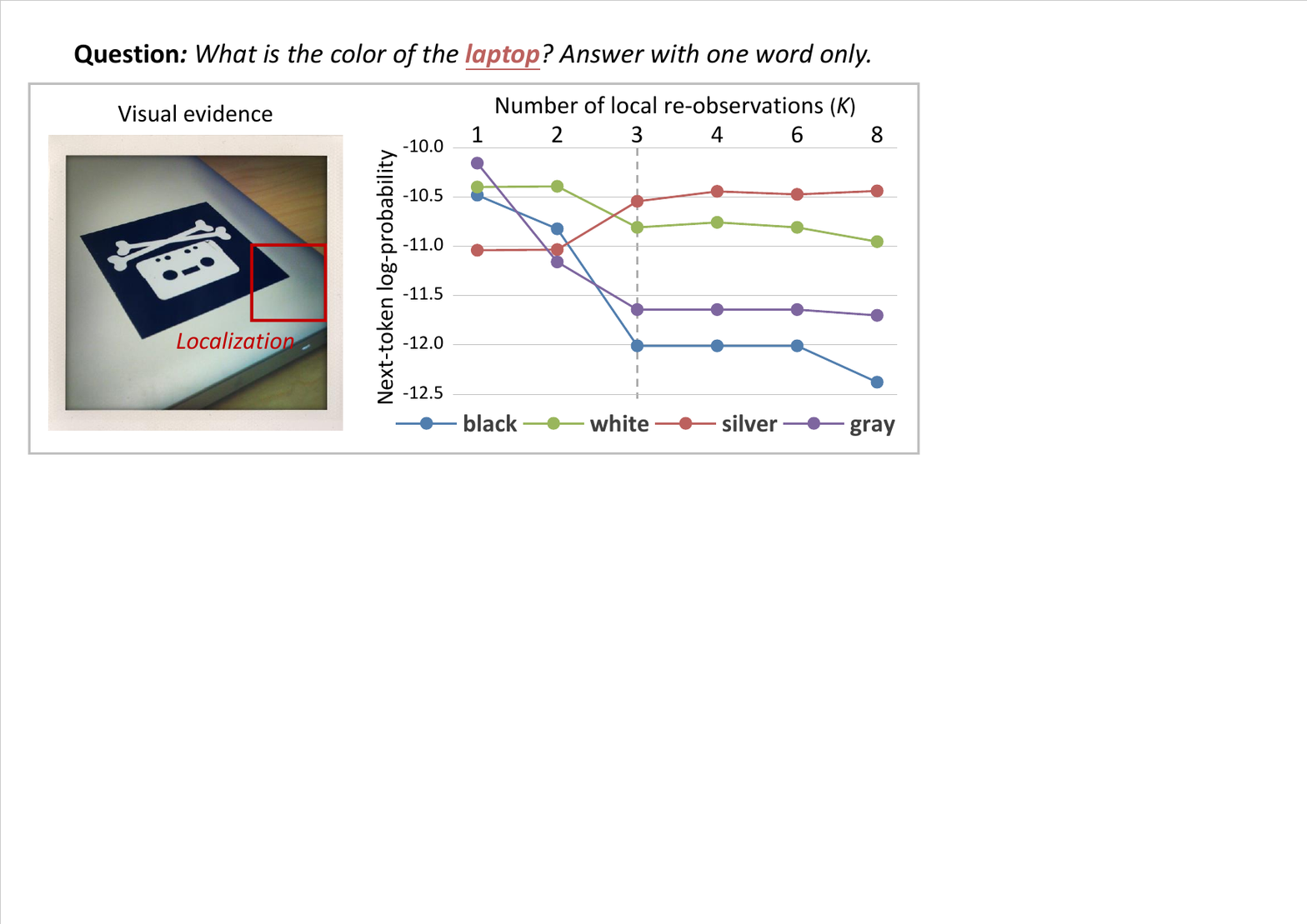}
	\vspace{-2.5mm}
	\caption{Effect of the number of local re-observations $K$.}
	\label{fig_local}
\end{figure}

\noindent\textbf{Effect of local re-observations.} 
Fig.~\ref{fig_local} illustrates the effect of $K$ on next-token predictions in a representative example. The visually supported candidate (“silver”) becomes top-ranked at $K$ = 3. Further increasing $K$ yields limited changes in candidate rankings, suggesting diminishing benefits from additional observations. The aggregate performance–efficiency trade-off is analyzed in Appendix E.8.

\section{Conclusion}
This work investigates LVLM hallucination from the perspective of visual ambiguity and further establish \textbf{obs1-obs4}, showing that ambiguity-induced semantic discrepancies increase across decoder layers while exhibiting heterogeneous recoverability. Leveraging these insights, we proposed RoCA, a training-free approach that estimates recovery potential via counterfactual-relative visual beliefs and selective consistency verification. RoCA coordinates amplification-aware visual residual recovery with residual-aware contrastive calibration according to estimated recoverability. Experiments validate that RoCA improves visual fidelity and overall performance, highlighting recoverability as a useful criterion for guiding decoding interventions.
{
	\small
	\bibliographystyle{ieeenat_fullname}
	\bibliography{main}
}


\end{document}